\ifdefined\pdftexversion
  \pdfoutput=1
\fi
\documentclass[10pt,twocolumn,letterpaper]{article}

\usepackage[T1]{fontenc}
\usepackage[margin=0.76in,top=0.75in,bottom=0.82in,columnsep=0.28in,footskip=30pt]{geometry}
\usepackage{amsmath}
\usepackage{newtxtext,newtxmath}
\usepackage{microtype}
\makeatletter
\providecommand{\MT@suspend@tagging}{}
\makeatother
\usepackage{graphicx}
\usepackage{xcolor}
\usepackage{algorithm}
\usepackage{algpseudocode}
\usepackage{enumitem}
\usepackage{titlesec}
\usepackage[font=small,labelfont=bf,labelsep=period,skip=5pt]{caption}
\usepackage[numbers,sort&compress]{natbib}
\usepackage{flushend}
\usepackage[unicode,bookmarksnumbered,colorlinks]{hyperref}

\definecolor{linkblue}{HTML}{155979}
\hypersetup{allcolors=linkblue,pdfdisplaydoctitle=true}
\setlist[itemize]{leftmargin=1.4em,itemsep=2pt,topsep=4pt,parsep=0pt}
\titleformat{\section}{\large\bfseries}{\thesection.}{0.45em}{}
\titleformat{\subsection}{\normalsize\bfseries\raggedright\hyphenpenalty=10000\exhyphenpenalty=10000\relax}{\thesubsection.}{0.45em}{}
\titlespacing*{\section}{0pt}{12pt plus 2pt minus 2pt}{5pt}
\titlespacing*{\subsection}{0pt}{9pt plus 2pt minus 1pt}{4pt}
\titlespacing*{\paragraph}{0pt}{7pt plus 1pt minus 1pt}{0.5em}

\renewenvironment{abstract}
  {\centerline{\large\bfseries Abstract}\vspace{5pt}\noindent\ignorespaces}
  {\par}

\title{CP-VLA: Coding Prior-Guided Visual Token Pruning\\
       for Efficient Vision-Language-Action Models}
\author{%
  Lei Xiong\textsuperscript{1}\quad
  Zihao Ren\textsuperscript{1}\quad
  Jinyu Qiu\textsuperscript{1}\quad
  Shi Lei\textsuperscript{1}\quad
  Feiyu Chen\textsuperscript{1}\quad
  Chaofan He\textsuperscript{2}\quad
  Shuyuan Zhu\textsuperscript{1,*}}
\newcommand{\affiliations}{%
  \textsuperscript{1}University of Electronic Science and Technology of China\qquad
  \textsuperscript{2}Peng Cheng Laboratory}
\newcommand{\correspondence}{%
  \href{mailto:eezsy@uestc.edu.cn}{\texttt{eezsy@uestc.edu.cn}}}
\date{}
\hypersetup{
  pdftitle={CP-VLA: Coding Prior-Guided Visual Token Pruning for Efficient Vision-Language-Action Models},
  pdfauthor={Lei Xiong, Zihao Ren, Jinyu Qiu, Shi Lei, Feiyu Chen, Chaofan He, Shuyuan Zhu}
}

\makeatletter
\renewcommand{\maketitle}{%
  \twocolumn[{%
    \centering
    {\fontsize{19}{22}\selectfont\bfseries\@title\par}
    \vspace{11pt}
    {\fontsize{11.5}{14}\selectfont\@author\par}
    \vspace{5pt}
    {\normalsize\affiliations\par}
    \vspace{3pt}
    {\small\correspondence\par}
    \vspace{15pt}
    \includegraphics[width=\textwidth]{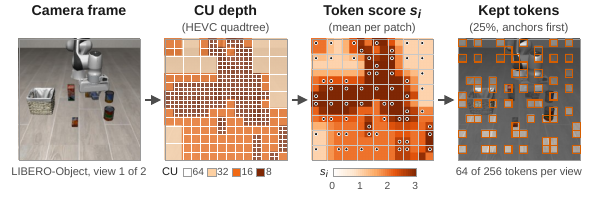}\par
    \captionsetup{hypcap=false}
    \captionof{figure}{Coding prior-guided visual token selection with CP-VLA. HEVC CU partition depths are aligned with the visual token grid and used to select tokens through depth-based ranking and spatial coverage constraints.}
    \label{fig:teaser}
    \vspace{12pt}
  }]%
}
\makeatother

\begin{document}
\maketitle
\raggedbottom
\begin{abstract}
Robotic manipulation with vision-language-action (VLA) models requires efficient inference over multimodal inputs, yet processing dense visual tokens increases computational cost. Existing training-free pruning methods often rely on model-internal computations, such as attention statistics or feature similarity, to estimate token importance. Meanwhile, visual signals must be compressed via a video codec before being fed into VLA models. Video codecs such as High Efficiency Video Coding (HEVC) encode spatial structure through coding unit (CU) partitions, providing a potential signal for token selection without additional neural computation. Motivated by this observation, we propose CP-VLA, a training-free visual token pruning framework guided by coding priors. CP-VLA extracts CU partition depths from HEVC streams and aligns them with the visual token grid to obtain patch-level scores. It then combines depth-based ranking with a spatial coverage constraint to select tokens before they enter the VLA backbone. A fallback mechanism preserves the full visual input for keyframes and when coding priors are unavailable or unreliable. Experiments on four LIBERO suites demonstrate that CP-VLA reduces inference latency (e.g., $1.81\times$ speedup on OpenVLA-OFT) while maintaining competitive task success rates relative to existing pruning baselines.
\end{abstract}

\section{Introduction}
\label{sec:intro}

Vision-language-action (VLA) models extend pretrained vision-language models to robotic manipulation by mapping visual observations and language instructions to executable actions~\cite{kim2025openvla,kim2025oft}.
In closed-loop operation, a policy repeatedly processes new observations to update its actions, making inference efficiency important.
Dense visual tokens from one or more camera views increase the input length and computational cost of the VLA backbone.
Pruning these tokens can improve inference efficiency, but random selection risks discarding information needed for manipulation.
A pruning strategy must therefore reduce computation while retaining informative visual content.

Existing visual token pruning methods commonly estimate token importance using attention statistics or visual-feature similarities~\cite{chen2024fastv,yang2025topv}.
Recent VLA-specific approaches further incorporate instruction relevance, action dynamics, or temporal context to adapt pruning to robotic manipulation~\cite{pei2026adp,wang2026specprune}.
These methods reduce visual redundancy, but typically select tokens using model-derived scores or representations obtained during policy execution.
Depending on the method, selection requires attention evaluation, feature comparisons, or the maintenance of historical representations.
Structural information already generated by a video processing pipeline offers another signal for selection without an additional neural importance-scoring procedure.

Visual signals must be compressed via a video codec before being fed into VLA models. As a classical video codec, High Efficiency Video Coding (HEVC) recursively partitions coding tree units into coding units (CUs), yielding a spatially varying partition structure~\cite{sullivan2012hevc}.
CU depth records the granularity of the encoder's partitioning decisions, with larger depths indicating finer local subdivisions.
It provides a structural criterion for allocating a limited token budget: regions with finer partitions can receive higher priority.
For robotic observations available as HEVC streams, partition information can be extracted from the bitstream without an additional neural module.
Previous studies have exploited compressed-domain information for video recognition and quality enhancement~\cite{wu2018compressed,zhu2024cpga}, while recent work has explored codec-guided or coding-inspired token compression for video-language models~\cite{sheng2026codec,fang2026vtc}.
Our work investigates the use of CU partition depth for visual token selection in VLA policies.

Using CU depth for VLA pruning requires spatial alignment and coverage.
The variable-sized coding regions must first be aligned with the vision encoder's regular patch grid to obtain token-level scores.
CU depth reflects coding decisions and provides no direct measure of task-conditioned semantic importance.
Selecting only high-scoring tokens can concentrate them in a small area, leaving other regions insufficiently represented and potentially discarding information needed for manipulation.
We therefore combine depth-based ranking with an explicit spatial coverage constraint.

In this work, we propose \textbf{CP-VLA}, a training-free framework for coding-prior-guided visual token pruning, as illustrated in Fig.~\ref{fig:teaser}.
For each camera view, CP-VLA aligns the CU-depth map with the visual token grid and scores each token by the mean depth within its valid patch region.
To maintain spatial coverage, it first selects depth-ranked representatives from local blocks within the budget, then fills any remaining slots with the highest-scoring unselected tokens.
The retained tokens preserve their original positional information and are passed to the VLA backbone together with the language and state inputs.
CP-VLA retains the full visual input at keyframes and bypasses pruning when the coding prior is missing, stale, or inconsistent with the corresponding RGB frame.
The resulting sequence is shorter on pruned observations, without retraining the policy or adding a neural scoring module.

We evaluate CP-VLA on OpenVLA-OFT~\cite{kim2025oft} using the four LIBERO task suites~\cite{liu2023libero}.
At a nominal retention ratio of 25\% for pruned observations, CP-VLA achieves a $1.81\times$ inference speedup over the unpruned baseline.
CP-VLA achieves competitive task success rates relative to existing pruning methods.
Evaluations across token budgets characterize the trade-off between inference latency and manipulation performance, including on long-horizon tasks.

The main contributions are summarized as follows:
\begin{itemize}
	\item We introduce CP-VLA, a training-free visual token pruning framework that reuses HEVC CU partition depth as a structural prior for VLA inference, without requiring attention-based or feature-similarity-based importance scoring.

	\item We design a coverage-constrained selection strategy that combines CU-to-token alignment, depth-based ranking, and local spatial representatives, together with a full-vision fallback for keyframes and unavailable or inconsistent priors.

	\item We evaluate CP-VLA on OpenVLA-OFT across the four LIBERO suites, demonstrating reduced inference latency with competitive task success rates relative to existing pruning baselines.
\end{itemize}

\section{Related Work}
\label{sec:related}

\paragraph{Vision-language-action models and efficient inference.}
Vision-language-action (VLA) models integrate visual perception and language understanding with action generation for robotic manipulation.
RT-2~\cite{zitkovich2023rt2} transfers knowledge from web-scale vision-language learning to robotic control through co-fine-tuning, while OpenVLA~\cite{kim2025openvla} provides an open-source policy that supports adaptation to downstream manipulation tasks.
Beyond discrete action token prediction, CogACT~\cite{li2024cogact} conditions a diffusion-based action module on vision-language representations, and $\pi_0$~\cite{black2025pi0} uses flow matching for continuous action generation.
OpenVLA-OFT~\cite{kim2025oft} further studies action decoding and fine-tuning, combining parallel decoding, action chunking, and continuous action representations to improve policy efficiency and performance.

Efficiency-oriented methods address different components of the VLA pipeline.
RoboMamba~\cite{liu2024robomamba} adopts a state-space backbone for efficient robotic reasoning and manipulation.
DeeR-VLA~\cite{yue2024deervla} adjusts inference depth through dynamic early exiting, whereas MoLe-VLA~\cite{zhang2025molevla} selectively activates language-model layers using a state-dependent router.
VLA-Cache~\cite{xu2025vlacache} exploits temporal continuity by reusing cached representations of minimally changed visual tokens across consecutive observations.
EfficientVLA~\cite{yang2025efficientvla} jointly considers language-layer pruning, task-aware visual token selection, and feature reuse in the diffusion action head.
In contrast to architectural redesign or layer scheduling, CP-VLA reduces the visual sequence processed by an existing VLA backbone without updating its parameters.
Its coding-derived selection criterion targets visual input redundancy and is complementary to improvements in action decoding.

\paragraph{Visual token pruning and compression.}
Token reduction has been extensively investigated for efficient vision transformers and multimodal models.
DynamicViT~\cite{rao2021dynamicvit} learns to progressively discard redundant tokens, EViT~\cite{liang2022evit} reorganizes tokens according to class-token attention, and ToMe~\cite{bolya2023tome} merges tokens with similar representations.
For vision-language models, FastV~\cite{chen2024fastv} uses attention from an early language-model layer to prune visual tokens in subsequent layers.
SparseVLM~\cite{zhang2025sparsevlm} combines text-guided sparsification with token recycling, while PyramidDrop~\cite{xing2025pyramiddrop} progressively reduces visual tokens across multiple model stages.
VisionZip~\cite{yang2025visionzip} combines vision-encoder attention with feature-based aggregation, and DivPrune~\cite{alvar2025divprune} emphasizes representational diversity when selecting tokens.
TopV~\cite{yang2025topv} formulates selection as an inference-time optimization problem, whereas SparseVILA~\cite{khaki2025sparsevila} decouples visual sparsification for context processing and generation.
For video inputs, PruneVid~\cite{huang2025prunevid} combines spatiotemporal token merging with query-dependent pruning to exploit redundancy across frames.

VLA-specific methods additionally account for the visual requirements of action generation.
ADP~\cite{pei2026adp} combines text-driven token selection with trajectory-based gating to adapt pruning across manipulation stages.
SpecPrune-VLA~\cite{wang2026specprune} integrates action-level and layer-level pruning with an action-aware controller.
These approaches use model-derived representations, attention, or policy-execution signals to guide token reduction.
CP-VLA instead obtains token-ranking scores from CU partition metadata and combines them with spatial coverage constraints before the VLA backbone.
The ranking procedure does not require attention-based importance estimation or visual-feature similarity computation.

\paragraph{Coding priors for visual understanding.}
Compressed-domain video analysis exploits information generated during video coding for downstream tasks.
CoViAR~\cite{wu2018compressed} uses compressed-video representations for action recognition, DMC-Net~\cite{shou2019dmcnet} learns discriminative motion cues from motion vectors and residuals, and MM-ViT~\cite{chen2022mmvit} models interactions among compressed-video modalities with a multimodal transformer.
For video object detection, Wang et al.~\cite{wang2019fastcompressed} use motion and residual information to support feature propagation.
For video object segmentation, Xu and Yao~\cite{xu2022covos} combine motion-vector-based mask propagation with residual-based correction.
Coding information has also been used for video question answering~\cite{kim2021videoqa} and compressed video quality enhancement~\cite{zhu2024cpga}.

More directly related to token reduction, Informative Patch Selection (IPS)~\cite{suzuki2023ips} uses decoded motion and residual information to exclude redundant patches from transformer-based video recognition.
Visual Token Coding~\cite{fang2026vtc} transfers predictive coding principles to the visual feature space, using inter-frame feature residuals for token selection and introducing spatial coverage constraints in its extended formulation.
Sheng et al.~\cite{sheng2026codec} use reference dependencies, motion vectors, and residuals to restrict candidate sets for token protection and temporal merging, with final decisions based on local feature comparisons.
CP-VLA differs in both its selection signal and its application to action generation.
It uses HEVC CU partition depth, which records the granularity of hierarchical spatial subdivision~\cite{sullivan2012hevc,kim2012hevcblocks}, as a structural prior for per-observation token ranking.
Rather than estimating temporal novelty from motion or residuals, CP-VLA aligns CU depth with the visual token grid and performs coverage-constrained selection for VLA inference.
The retained tokens remain outputs of the original vision encoder; coding metadata guides their selection rather than replacing their visual representations.

\section{Method}
\label{sec:method}

\begin{figure*}[t]
	\centering
	\includegraphics[width=\textwidth]{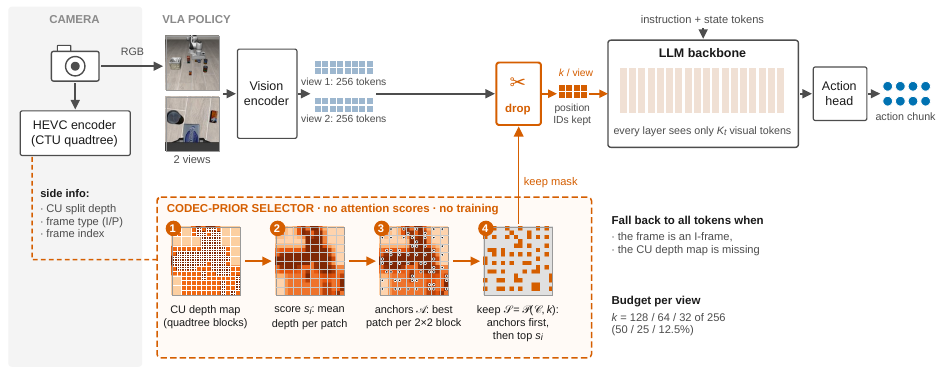}
	\caption{Overview of CP-VLA. CU partition depths are aligned with the visual token grid to obtain patch-level scores. A multi-view token budget and local spatial anchors guide selection from the projected visual embeddings. Retained tokens preserve their original position indices and are combined with language and state embeddings for action prediction. Full-vision fallback retains the complete visual sequence when pruning is bypassed.}
	\label{fig:overview}
\end{figure*}

In this section, we present CP-VLA, a training-free framework for coding-prior-guided visual token pruning.
We first introduce the overall framework, followed by coding-prior extraction, token-grid alignment, and coverage-constrained selection.
Finally, we describe how the retained tokens are integrated into the multimodal sequence for action prediction, together with the full-vision fallback mechanism.

\subsection{Problem Formulation and Overview}
\label{sec:method-overview}

At inference step $t$, a VLA policy receives a language instruction $\ell$, robot state $\mathbf{r}_t$, and RGB observations $\{I_t^c\}_{c=1}^{C}$ from $C$ camera views.
The pretrained vision encoder $f_{\mathrm{vis}}$ extracts visual features from each observation, and the modality connector $f_{\mathrm{proj}}$ maps them to the backbone embedding space:
\begin{equation}
	X_t^c
	= f_{\mathrm{proj}}\!\left(f_{\mathrm{vis}}(I_t^c)\right)
	\in\mathbb{R}^{N_c\times d},
	\label{eq:visual_embeddings}
\end{equation}
where $N_c$ is the number of output visual tokens for view $c$ and $d$ is the backbone embedding dimension.
These embeddings form a spatial token grid, which we write in sequence form as $X_t^c=(\mathbf{x}_{t,0}^c,\ldots,\mathbf{x}_{t,N_c-1}^c)$.
CP-VLA selects a subset of these embeddings before multimodal backbone processing, while keeping the pretrained policy parameters fixed.

As illustrated in Fig.~\ref{fig:overview}, CP-VLA consists of three stages.
First, we extract CU partition depths from the HEVC stream corresponding to each observation and construct a spatial depth map.
Second, we align this map with the visual token grid and aggregate the depths within each token region to obtain patch-level scores.
Third, we allocate a multi-view token budget and combine depth-based ranking with local spatial anchors to select the retained tokens.
The selected embeddings preserve their original order and position indices and are combined with the language and state inputs for action prediction.
A full-vision fallback retains the complete visual sequence for intra/keyframes and observations with unavailable, stale, or inconsistent coding priors.

\subsection{Coding-Prior Extraction}
\label{sec:prior-extraction}

HEVC recursively partitions coding tree units into coding units (CUs), forming a hierarchical spatial partition~\cite{sullivan2012hevc,kim2012hevcblocks}.
The partition depth records the subdivision level of each CU, with larger depths indicating finer spatial partitions.
For each observation $I_t^c$, we extract the CU partition depths from the corresponding HEVC stream during decoding.
We construct a CU-depth map $\widehat{D}_t^c$ by assigning each image location the partition depth of its corresponding CU.

To use this coding information for token selection, we align $\widehat{D}_t^c$ with the visual token grid and aggregate the depths within each token region to obtain patch-level scores, as described in Sec.~\ref{sec:alignment}.
These scores guide visual token selection under a prescribed budget.

\subsection{Aligning Coding Priors with Visual Tokens}
\label{sec:alignment}

CU partitions have variable spatial sizes, whereas visual embeddings are organized on a regular grid.
Image resizing and padding further affect the correspondence between coding regions and visual tokens.
We therefore transform the CU-depth map using the same resizing geometry and padding offsets as the RGB observation.
The depth map and a binary validity mask are resized with nearest-neighbor interpolation.
The transformed mask takes a value of one at image-supported locations and zero in padded regions.

Let $D_t^c$ and $M_t^c$ denote the aligned depth map and validity mask, respectively, and let $R_i^c$ be the spatial region corresponding to token $i$.
With $p$ indexing pixels, the number of valid pixels in this region is $\nu_{t,i}^c=\sum_{p\in R_i^c}M_t^c(p)$.
We compute the token score as
\begin{equation}
	s_{t,i}^c=
	\begin{cases}
		\displaystyle
		\frac{\sum_{p\in R_i^c}M_t^c(p)D_t^c(p)}{\nu_{t,i}^c},
		& \nu_{t,i}^c>0,\\[6pt]
		0, & \text{otherwise}.
	\end{cases}
	\label{eq:depth_score}
\end{equation}
Equation~\eqref{eq:depth_score} averages CU depths over the valid portion of each token region, aggregating contributions from the CUs that overlap it.
This produces a scalar score for each visual token while preserving its spatial correspondence with the coding structure.
For each available view, we define the eligible token set as $\mathcal{V}_t^c=\{i\in\{0,\ldots,N_c-1\}:\nu_{t,i}^c>0\}$.
Partially padded regions are scored using their valid pixels, while regions containing only padding are excluded from selection.

\subsection{Budget Allocation and Coverage-Constrained Selection}
\label{sec:selection}

\paragraph{Multi-view budget allocation.}
For camera view $c$ at inference step $t$, $n_t^c=|\mathcal{V}_t^c|$ denotes the number of eligible visual tokens.
The total number of eligible tokens across the $C$ views is $N_{t,\mathrm{valid}}=\sum_{c=1}^{C}n_t^c$.
We use a retention ratio $\rho$ to control the total number of retained tokens.
To preserve a minimum representation of each view, we specify a minimum per-view quota $m$ and reserve $f_t^c=\min\{m,n_t^c\}$ tokens for view $c$.
The total token budget $K_t$ for an observation processed with pruning is then defined as
\begin{equation}
	K_t=\min\!\left\{
	N_{t,\mathrm{valid}},\;
	\max\!\left(
	\left\lceil\rho N_{t,\mathrm{valid}}\right\rceil,
	\sum_{c=1}^{C}f_t^c
	\right)
	\right\}.
	\label{eq:effective_budget}
\end{equation}
This budget accommodates the minimum per-view quotas and is bounded by the total number of eligible tokens.

Each view is assigned a positive allocation weight $w_c$.
After reserving the initial quotas, we distribute the remaining $K_t-\sum_{c=1}^{C}f_t^c$ tokens among views with available capacity in proportion to their weights.
The weighted allocations are rounded down and capped by each view's remaining capacity.
Any leftover tokens are assigned successively to the eligible view with the largest deficit from its unrounded weighted allocation, with ties resolved by camera order.
Let $k_t^c$ denote the resulting number of tokens allocated to view $c$ for retention.
The per-view budgets satisfy $f_t^c\leq k_t^c\leq n_t^c$ and $\sum_{c=1}^{C}k_t^c=K_t$.

\paragraph{Coverage-constrained depth selection.}
Global depth ranking can concentrate selected tokens in regions with fine coding partitions.
To distribute the retained tokens across the observation, we partition the token grid into non-overlapping $b\times b$ blocks and select local spatial anchors, using $b=2$.
For a candidate set $\mathcal{Q}\subseteq\mathcal{V}_t^c$, each block $B$ containing at least one candidate contributes its highest-scoring token:
\begin{equation}
	a_{t,B}^c(\mathcal{Q})=
	\operatorname*{arg\,max}_{i\in B\cap\mathcal{Q}}s_{t,i}^c.
	\label{eq:local_anchor}
\end{equation}
Let $\mathcal{A}=\mathcal{A}_t^c(\mathcal{Q})$ denote the resulting anchor set and $\mathcal{U}=\mathcal{Q}\setminus\mathcal{A}$ the remaining candidates.
For a requested selection size $k\leq|\mathcal{Q}|$, we define the coverage-constrained selection operator as
\begin{equation}
	\mathcal{P}_t^c(\mathcal{Q},k)=
	\begin{cases}
		\operatorname{TopK}_{s}(\mathcal{A},k),
		& k<|\mathcal{A}|,\\[3pt]
		\mathcal{A}\cup\operatorname{TopK}_{s}(\mathcal{U},k-|\mathcal{A}|),
		& \text{otherwise}.
	\end{cases}
	\label{eq:selection}
\end{equation}
Here, $\operatorname{TopK}_{s}(\mathcal{Q},k)$ returns the $k$ highest-scoring indices in $\mathcal{Q}$ according to Eq.~\eqref{eq:depth_score}, with $\operatorname{TopK}_{s}(\mathcal{Q},0)=\varnothing$.
Ties in both anchor selection and ranking are resolved by ascending original token index.
When $k\geq|\mathcal{A}|$, each non-empty block contributes an anchor, and the remaining budget is filled with the highest-scoring non-anchor tokens.
When $k<|\mathcal{A}|$, the selection consists of the $k$ highest-scoring anchors.

\begin{figure}[t]
	\centering
	\includegraphics[width=\linewidth]{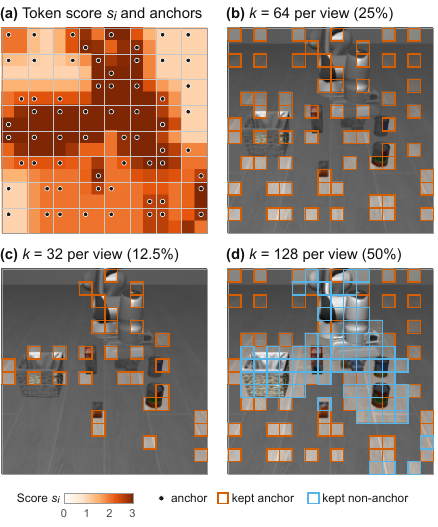}
	\caption{Coverage-constrained depth selection. Each non-empty local block provides its highest-scoring candidate as an anchor. Anchors are selected first, and the remaining budget is filled by depth-based ranking. At budgets smaller than the anchor set, the highest-scoring anchors are retained.}
	\label{fig:selection}
\end{figure}

We first use this operator to construct a candidate set and then apply it within that set to select the final tokens.
Let $\eta\in[\rho,1]$ be the candidate retention ratio, $q_t^c$ the candidate-set size, $\mathcal{C}_t^c$ the candidate set, and $\mathcal{S}_t^c$ the final retained set for view $c$.
The two stages are defined as
\begin{equation}
	\begin{aligned}
		q_t^c &= \min\!\left\{n_t^c,
		\max\!\left(k_t^c,\left\lceil\eta n_t^c\right\rceil\right)\right\},\\
		\mathcal{C}_t^c &= \mathcal{P}_t^c(\mathcal{V}_t^c,q_t^c),\\
		\mathcal{S}_t^c &= \mathcal{P}_t^c(\mathcal{C}_t^c,k_t^c).
	\end{aligned}
	\label{eq:candidate_selection}
\end{equation}
Both stages use the CU-depth scores in Eq.~\eqref{eq:depth_score} and the same spatial blocks.
Fig.~\ref{fig:selection} illustrates the selection at different token budgets.

\subsection{Position-Preserving Integration and Full-Vision Fallback}
\label{sec:fallback}

\paragraph{Position-preserving integration.}
For each view, we sort the indices in $\mathcal{S}_t^c$ in ascending original order, denoted by $i_1<\cdots<i_{k_t^c}$, and gather the corresponding embeddings:
\begin{equation}
	\widetilde{X}_t^c=
	(\mathbf{x}_{t,i_1}^c,\ldots,\mathbf{x}_{t,i_{k_t^c}}^c)
	\in\mathbb{R}^{k_t^c\times d}.
	\label{eq:gather}
\end{equation}
The retained sequence consists of $k_t^c$ embeddings in the backbone embedding space.
We gather their original position indices together with the embeddings.
Let $o_c$ be the start position of view $c$ in the unpruned multimodal sequence.
A selected token with original index $i_j$ is assigned position index $o_c+i_j$.
The position indices of the other modalities also follow the unpruned sequence layout.

\paragraph{Full-vision fallback.}
CP-VLA retains the full visual input across all camera views when any view is an intra-coded frame or a keyframe, or when a required coding prior is unavailable, stale, or inconsistent with the corresponding RGB observation.
Let $b_t\in\{0,1\}$ indicate whether fallback is activated, with $b_t=1$ selecting the full-vision branch and $b_t=0$ selecting the pruned branch.
The visual input for view $c$ is
\begin{equation}
	X_{t,\mathrm{in}}^c=
	\begin{cases}
		X_t^c, & b_t=1,\\
		\widetilde{X}_t^c, & b_t=0.
	\end{cases}
	\label{eq:full_vision_fallback}
\end{equation}
The corresponding number of retained visual tokens is
\begin{equation}
	N_{t,\mathrm{used}}=
	\begin{cases}
		\displaystyle\sum_{c=1}^{C}N_c, & b_t=1,\\[3pt]
		K_t, & b_t=0.
	\end{cases}
	\label{eq:actual_token_count}
\end{equation}
The requested ratio $\rho$ controls the valid-token budget, and $N_{t,\mathrm{used}}/\sum_cN_c$ gives the realized retention ratio relative to the full visual input.

\paragraph{Multimodal sequence assembly and action prediction.}
Let $X^{\mathrm{txt}}$ and $X_t^{\mathrm{state}}$ denote the instruction and robot-state embeddings produced by the original policy, respectively.
We concatenate the visual sequences with these embeddings to form the multimodal input:
\begin{equation}
	Z_t =
	\left(
	X_{t,\mathrm{in}}^1
	\oplus\cdots\oplus
	X_{t,\mathrm{in}}^C
	\right)
	\oplus X^{\mathrm{txt}}
	\oplus X_t^{\mathrm{state}},
	\label{eq:multimodal_input}
\end{equation}
where $\oplus$ denotes concatenation along the token dimension.
Special-token embeddings follow the policy's original input template and are omitted from the notation.
The assembled sequence retains the original position indices of its constituent tokens, and its attention mask is updated to match the selected sequence.
Let $P_t$ and $\mathcal{M}_t^{\mathrm{attn}}$ denote the resulting position indices and attention mask, respectively.
The action chunk is predicted as
\begin{equation}
	\widehat{\mathbf{A}}_t
	= f_{\theta}\!\left(
	Z_t;\,P_t,\mathcal{M}_t^{\mathrm{attn}}
	\right),
	\label{eq:action_inference}
\end{equation}
where $f_{\theta}$ denotes the pretrained policy's multimodal backbone and action-generation procedure with parameters $\theta$, and $\widehat{\mathbf{A}}_t$ is the predicted action chunk.
Algorithm~\ref{alg:pipeline} summarizes the inference procedure.

\begin{algorithm}[t]
	\caption{CP-VLA inference for one observation.}
	\label{alg:pipeline}
	\small
	\begin{algorithmic}[1]
		\Require RGB observations $\{I_t^c\}_{c=1}^{C}$; available HEVC coding priors and frame metadata; instruction $\ell$ and state $\mathbf{r}_t$.
		\Require Retention ratio $\rho$, candidate ratio $\eta$, minimum quota $m$, camera weights $\{w_c\}$, and block size $b$.
		\Ensure Predicted action chunk $\widehat{\mathbf{A}}_t$.

		\State Compute visual embeddings $\{X_t^c\}$ using Eq.~\eqref{eq:visual_embeddings}.
		\State Obtain instruction and state embeddings $X^{\mathrm{txt}}$ and $X_t^{\mathrm{state}}$ using the original policy.
		\State Obtain visual position sequences $\{P_t^c\}$ from the unpruned multimodal layout.
		\State Initialize $J_t^c\gets(0,\ldots,N_c-1)$ for all views.
		\State Determine $b_t$ using the fallback conditions in Sec.~\ref{sec:fallback}.

		\If{$b_t=0$}
		\For{$c=1,\ldots,C$}
		\State Align the CU-depth map and validity mask with the visual token grid.
		\State Compute scores $\{s_{t,i}^c\}$ using Eq.~\eqref{eq:depth_score}.
		\State Obtain $\mathcal{V}_t^c$ and $n_t^c\gets|\mathcal{V}_t^c|$.
		\EndFor

		\State Compute $K_t$ using Eq.~\eqref{eq:effective_budget} and allocate per-view budgets $\{k_t^c\}$.

		\For{$c=1,\ldots,C$}
		\State $q_t^c\gets\min\{n_t^c,\max(k_t^c,\lceil\eta n_t^c\rceil)\}$.
		\State $\mathcal{C}_t^c\gets\mathcal{P}_t^c(\mathcal{V}_t^c,q_t^c)$.
		\State $\mathcal{S}_t^c\gets\mathcal{P}_t^c(\mathcal{C}_t^c,k_t^c)$.
		\State $J_t^c\gets\operatorname{sort}_{\uparrow}(\mathcal{S}_t^c)$.
		\EndFor
		\EndIf

		\For{$c=1,\ldots,C$}
		\State $X_{t,\mathrm{in}}^c\gets X_t^c[J_t^c]$.
		\State $P_{t,\mathrm{in}}^c\gets P_t^c[J_t^c]$.
		\EndFor

		\State Assemble $Z_t$ using Eq.~\eqref{eq:multimodal_input}.
		\State Combine retained visual and original non-visual positions into $P_t$, and update the attention mask $\mathcal{M}_t^{\mathrm{attn}}$.
		\State $\widehat{\mathbf{A}}_t\gets f_{\theta}(Z_t;P_t,\mathcal{M}_t^{\mathrm{attn}})$.
		\State \Return $\widehat{\mathbf{A}}_t$.
	\end{algorithmic}
\end{algorithm}

\section{Experiments}
\label{sec:experiments}

\subsection{Experimental Setup}
\label{sec:setup}

We evaluate the proposed CP-VLA using OpenVLA-OFT~\cite{kim2025oft} on the four LIBERO task suites: Spatial, Object, Goal, and Long~\cite{liu2023libero}.
Task success rate and inference latency are used to assess manipulation performance and inference efficiency, respectively.
Speedup is computed as the ratio of the unpruned policy's latency to that of the pruning configuration.
We compare CP-VLA with the unpruned policy, FastV~\cite{chen2024fastv}, DivPrune~\cite{alvar2025divprune}, ADP~\cite{pei2026adp}, and random token selection.

The policy receives observations from two camera views, each contributing 256 visual tokens, resulting in 512 visual tokens per query before pruning.
We consider nominal retention ratios of 50\%, 25\%, and 12.5\%, corresponding to target budgets of 256, 128, and 64 visual tokens per query, respectively.
These budgets apply to pruned queries, while queries that trigger full-vision fallback retain the complete visual sequence.

\begin{figure}[!t]
	\centering
	\includegraphics[width=\linewidth]{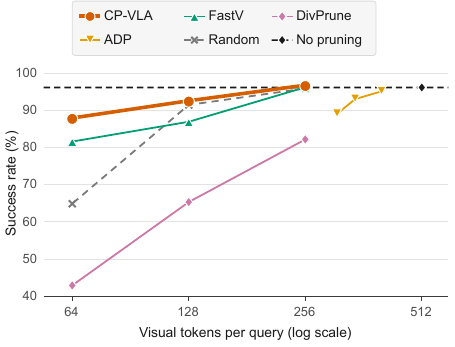}
	\caption{Task success rates of OpenVLA-OFT on LIBERO under different nominal visual token budgets. CP-VLA is evaluated at target budgets of 256, 128, and 64 tokens per pruned query, compared with the 512-token unpruned input.}
	\label{fig:sr-token}
\end{figure}

\begin{figure}[!t]
	\centering
	\includegraphics[width=\linewidth]{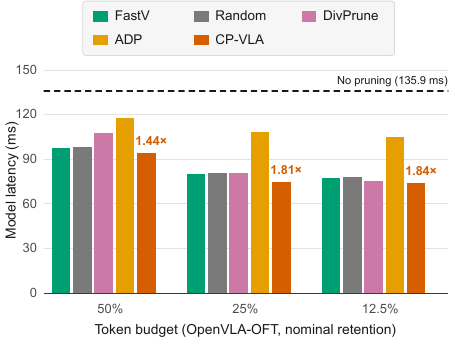}
	\caption{Model inference latency of CP-VLA and baseline pruning methods on OpenVLA-OFT at different nominal visual token retention ratios.}
	\label{fig:latency}
\end{figure}

\begin{figure*}[!t]
	\centering
	\includegraphics[width=\textwidth]{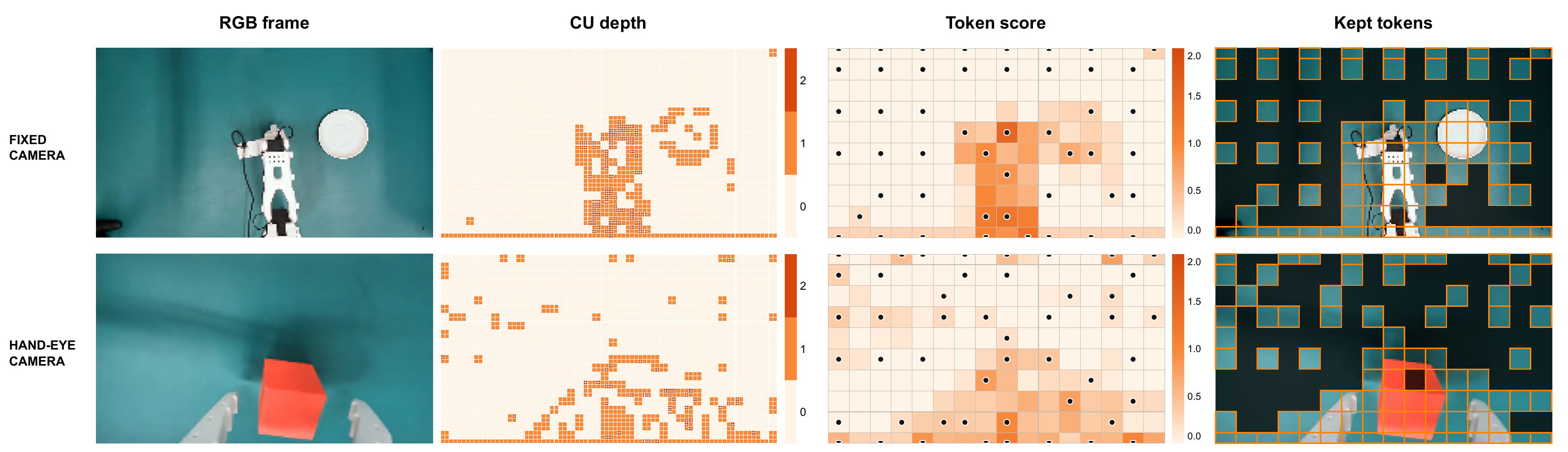}
	\caption{Real-world token selection on an SO-101 robot arm using OpenVLA-OFT with CP-VLA at a 50\% nominal visual token budget. The top and bottom rows show the fixed and hand-eye camera views, respectively.}
	\label{fig:real_visualization}
\end{figure*}

\subsection{Success--Token Trade-off}
\label{sec:main-results}

Fig.~\ref{fig:sr-token} presents the task success rates of CP-VLA and the compared methods under different nominal visual token budgets.
At 50\% nominal retention, CP-VLA achieves 96.50\% success with a budget of 256 tokens, compared with 96.12\% for the unpruned 512-token policy.
Reducing the budget to 128 tokens, corresponding to 25\% retention, yields 92.32\% success, a decrease of 3.80 percentage points relative to the unpruned policy.
At the more aggressive budget of 64 tokens, corresponding to 12.5\% retention, the success rate decreases to 87.68\%.
These results show that CP-VLA maintains success close to the unpruned policy at the 256-token setting, while smaller budgets introduce a larger performance reduction.

Compared with FastV, CP-VLA achieves higher task success at both the 128-token and 64-token nominal budgets.
At 128 tokens, CP-VLA achieves 92.32\% success, compared with 86.90\% for FastV, an improvement of 5.42 percentage points.
At 64 tokens, the success rates are 87.68\% for CP-VLA and 81.58\% for FastV, increasing the improvement to 6.10 percentage points.

\subsection{Inference Latency Comparison}
\label{sec:latency}

Fig.~\ref{fig:latency} compares model inference latency on OpenVLA-OFT at nominal visual token retention ratios of 50\%, 25\%, and 12.5\%.
CP-VLA achieves lower latency than FastV, DivPrune, VLA-ADP, and random token selection at all three ratios.
Relative to the 135.9\,ms unpruned baseline, CP-VLA achieves speedups of $1.44\times$, $1.81\times$, and $1.84\times$ at 50\%, 25\%, and 12.5\% retention, respectively.

Reducing the nominal retention ratio from 25\% to 12.5\% provides only a small additional speedup, from $1.81\times$ to $1.84\times$.
Over the same budget change, task success decreases from 92.32\% to 87.68\% (Fig.~\ref{fig:sr-token}).
The 25\% setting therefore retains higher task success with nearly the same model inference latency as the 12.5\% setting.

\begin{figure}[!t]
	\centering
	\includegraphics[width=\linewidth]{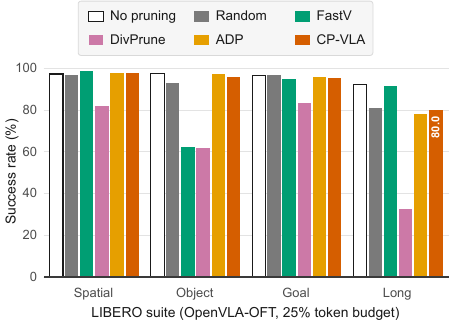}
	\caption{Task success rates across the four LIBERO suites using OpenVLA-OFT. CP-VLA is evaluated at 25\% nominal visual token retention, corresponding to a target budget of 128 visual tokens per pruned query. The unpruned policy uses all 512 visual tokens.}
	\label{fig:per-suite}
\end{figure}

\subsection{Qualitative Analysis}
\label{sec:qualitative}

Fig.~\ref{fig:real_visualization} shows visual token selection during a real-world rollout on an SO-101 robot arm. We ran OpenVLA-OFT with CP-VLA at a nominal visual token retention ratio of 50\%. The task was to place a red cube in a white dish. For each camera view, the figure shows how the CU-depth map translates into scores on the visual token grid and where the retained tokens fall in the original image.

In the fixed camera view, higher token scores appear around the arm and parts of the dish boundary, where retained tokens are more densely grouped. In the hand-eye view, denser groups appear around the red cube and the gripper. Both views also retain scattered tokens over lower-scoring parts of the tabletop. This pattern illustrates the roles of the two selection criteria: spatial anchors distribute retained tokens across each view, while CU-depth ranking allocates additional tokens to higher-scoring regions.

\subsection{Results Across LIBERO Suites}
\label{sec:per-suite}

Fig.~\ref{fig:per-suite} compares task success across the four LIBERO suites using OpenVLA-OFT.
At 25\% nominal visual token retention, CP-VLA maintains success rates above 95\% on Spatial, Object, and Goal, closely matching the unpruned policy.
The advantage over FastV and DivPrune is particularly pronounced on Object, where CP-VLA preserves success close to the full-vision reference while both competing methods exhibit substantial performance drops.
These results demonstrate the effectiveness of CP-VLA in maintaining strong manipulation performance under a reduced visual token budget.

CP-VLA also achieves success rates comparable to VLA-ADP across all four suites.
On Long, CP-VLA reaches 80.0\% success, slightly outperforming VLA-ADP and substantially outperforming DivPrune.
The competitive performance relative to action-aware pruning further supports the use of coding priors to guide visual token selection for robotic manipulation.

\section{Conclusion}
\label{sec:conclusion}

In this paper, we propose CP-VLA, a training-free visual token pruning framework that exploits HEVC coding priors for efficient VLA inference.
Specifically, we align CU partition depths with the visual token grid to obtain patch-level scores and combine depth-based ranking with local spatial anchors to select a compact visual sequence.
Token selection is performed before the VLA backbone and requires no additional neural scoring module.
A full-vision fallback retains the complete visual input for intra-coded frames, keyframes, and observations with unavailable, stale, or mismatched coding priors.
Experiments with OpenVLA-OFT on the four LIBERO suites demonstrate reduced inference latency with competitive task success rates relative to pruning baselines.
At a nominal visual token retention ratio of 25\%, CP-VLA achieves a $1.81\times$ inference speedup over the unpruned policy.

\begingroup
\interlinepenalty=10000

\endgroup
\end{document}